\documentclass[10pt,twocolumn,letterpaper]{article}

\usepackage[pagenumbers]{cvpr}   

\newcommand{\std}[1]{{\tiny$\pm$#1}}

\makeatletter
\newcommand{\citeTODO}[1]{{\color{red}[\def\ct@sep{}\@for\ct@k:=#1\do{\ct@sep\expandafter\detokenize\expandafter{\ct@k}\def\ct@sep{,\allowbreak\ }}]}}
\makeatother

\graphicspath{{img/}}

\renewcommand{\paragraph}[1]{\par\vspace{.5em}\noindent\textbf{#1}\hspace{.5em}}

\usepackage{colortbl}
\definecolor{groupbg}{gray}{0.92}
\definecolor{oursheadbg}{HTML}{F5D0D5}
\definecolor{oursbg}{HTML}{FDF0F2}
\definecolor{ablbg}{HTML}{E4E6F3}   



\usepackage{xspace}
\newcommand{\method}{CoTaP\xspace}

\usepackage{iftex}
\ifXeTeX
  \usepackage{fontspec}
\fi

\makeatletter\newcommand{\backrefonly}[1]{\Hy@backout{#1}}\makeatother

\definecolor{cvprblue}{rgb}{0.21,0.49,0.74}
\usepackage[pagebackref,breaklinks,colorlinks,allcolors=cvprblue]{hyperref}

\def\confName{CVPR}
\def\confYear{2027}

\title{\method: Co-Evolving Tools and Policy for Medical VLM Agents}

\author{
Nanxu Gong\textsuperscript{1} \quad Ting Xu\textsuperscript{1} \quad Lianyu Wang\textsuperscript{1} \quad Xian Lin\textsuperscript{1}\\
Yangqin Feng\textsuperscript{2} \quad Huazhu Fu\textsuperscript{3} \quad Meng Wang\textsuperscript{1} \quad Ching-Yu Cheng\textsuperscript{1,2}\\[0.6em]
\textsuperscript{1}National University of Singapore \quad \textsuperscript{2}Singapore Eye Research Institute \quad \textsuperscript{3}A*STAR
}

\begin{document}
\maketitle

\begin{abstract}
Medical vision-language model (VLM) agents answer diagnostic questions by calling expert tools, but they suffer from \emph{deference collapse}, following their tools whether the tools are right or not.
Existing methods optimize only one side, either training the policy with reinforcement learning (RL) on fixed tools or designing tools and workflows around a frozen policy, and neither resolves this problem.
Training the policy with RL on fixed tools cannot remove this deference, since following the tools is rewarded on most questions and a wrong output looks like a right one.
Improving the tools around a frozen policy reduces deference only partly, because the policy never learns to use the improved evidence.
Resolving deference collapse thus requires the tools and the policy to evolve together.
We propose \method, which co-evolves the policy and the tool library within the same RL run.
In each iteration, a tool optimizer and a policy optimizer analyze the failures of the current system and plan one joint update for both parts.
The tool optimizer generates, rewrites or deletes tools so that the library supplies the evidence the policy is missing.
The policy optimizer guides the policy through pilot rollouts toward behaviors it does not sample on its own.
On four external medical benchmarks, \method outperforms all compared methods, and raises Qwen3.5-4B to 75.9\% accuracy on ophthalmology, compared with 69.9\% for RL with a fixed library and 69.1\% for the strongest agentic framework.
It also lowers the rate of adopting a wrong tool grade from 65.4\% to 36.2\%, the lowest among all tool-using methods.
Code is publicly available at \href{https://github.com/NanxuGong/CoTaP}{https://github.com/NanxuGong/CoTaP}.
\end{abstract}

\section{Introduction}
\label{sec:intro}

\begin{figure}[t]
  \centering
  \includegraphics[width=\linewidth]{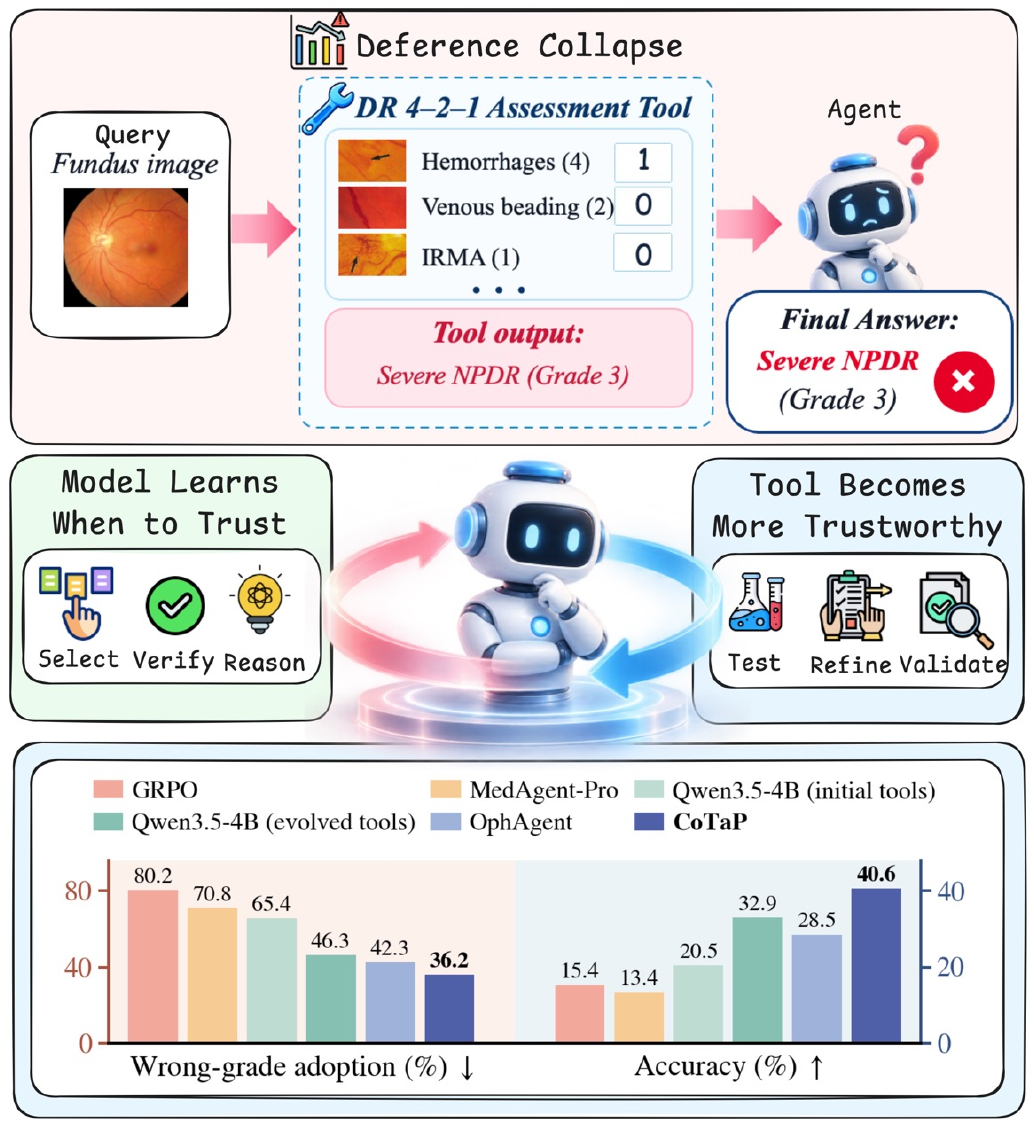}
  \caption{\textbf{Deference collapse.} With a fixed tool library, the agent copies a DR tool's wrong grade. \method co-evolves the policy and the tool library. Bottom: wrong-grade adoption and accuracy on 298 external DR questions where the grading tool is wrong.}
  \label{fig:teaser}
\end{figure}

Medical vision-language model (VLM) agents increasingly answer diagnostic questions by calling a library of auxiliary tools, such as disease classifiers, lesion segmenters, grading models, measurement routines and guideline lookups~\cite{wong2026ophagent,wang2026medagent,fallahpour2025medrax}.
How well such an agent performs depends on two components.
The \emph{policy} decides which tools to call, how to read their outputs and how to turn them into an answer.
The \emph{tool library}, or harness, decides what evidence is available to the policy and in what form it arrives.
A diagnosis is thus a joint product of the two, in which the library generates the evidence and the policy reasons over it.
A reliable agent requires both accurate and dependable evidence from the library and its proper use by the policy.

In practice, medical agents often fall short of this.
They follow their tools whether or not the tools are correct, a behavior we term \textbf{deference collapse}.
On 298 external diabetic retinopathy (DR) grading questions where the grading tool is wrong, an untrained \mbox{Qwen3.5-4B} agent adopts the wrong grade in 65.4\% of cases and answers only 20.5\% of them correctly (\cref{fig:teaser}).
This failure stems from both components: the grading tool reports an incorrect grade as a confident verdict, and the policy adopts this verdict.

Existing work on VLM agents improves one of the two components and keeps the other fixed.
1)~\emph{Harness-side methods} build or evolve the tools and workflows around a frozen VLM, either by hand~\cite{wong2026ophagent,wang2026medagent,fallahpour2025medrax} or with an LLM that writes programs and tools for the task~\cite{gupta2023visual,suris2023vipergpt,hu2024visual}.
The evidence can improve, but the policy that reasons over it is unchanged and has never learned to use the new evidence.
2)~\emph{Policy-side methods} train the VLM to use its tools~\cite{liu2024llava}, increasingly with reinforcement learning (RL)~\cite{zheng2026deepeyes,fan2026grit,su2025openthinkimg}, also in medicine~\cite{lu2026medvistagym,xia2026mmedagent}, while the tool library stays as it was built.
The policy can improve, but only on the evidence that the fixed library generates, so an incorrect verdict keeps reaching it in the same confident form.
Neither side resolves deference collapse on the questions above.
The OphAgent and MedAgent-Pro frameworks still adopt the wrong grade in 42.3\% and 70.8\% of cases, and RL on a fixed library~\cite{shao2024deepseekmath} raises the adoption rate to 80.2\% and lowers accuracy on these questions to 15.4\% (\cref{fig:teaser}).
These two limitations call for improving both components together, since improved evidence takes effect only when the policy is trained to use it, and policy training is effective only when the evidence is accurate and dependable.
This leads to \textbf{Q1:} \emph{how can the tool library and the policy be improved together?}

Improving both components together raises a further question, because a given failure can be addressed by changing the tools, the policy, or both, and the appropriate choice differs from one failure to another.
For example, when a tool is wrong on most inputs of a certain kind, revising or deleting the tool is more effective than training the policy to work around it, whereas when the evidence is accurate but misused, the change belongs to the policy.
We therefore ask \textbf{Q2:} \emph{for each failure, how should the improvement be divided between tools and policy?}

To answer these questions, we propose \textbf{Co}-evolving \textbf{T}ools \textbf{a}nd \textbf{P}olicy for medical VLM agents (\method), which improves the tool library and the policy within one RL run.
In each iteration, a \emph{tool optimizer} and a \emph{policy optimizer}, two LLMs, study the current failures and plan one \textbf{joint update} that addresses each failure by changing the tools, the policy, or both.
Each optimizer first proposes changes on its own side and may request changes from the other, and the two then commit a consistent set of changes.
On the tool side, the update consists of executable edits that generate tools for evidence the library lacks, rewrite tools whose outputs are hard to use, and delete tools that mislead, so that the library supplies accurate and dependable evidence.
On the policy side, the update takes the form of \textbf{pilot rollouts}, in which the policy optimizer steers the policy along tool-calling paths and judgments it would not sample on its own, turning each diagnosed failure into experience that RL can learn from directly.
From the next iteration on, the policy is trained on the evidence of the edited library, and the next update is planned from the failures that remain.
In this way, the evidence and its use improve within the same training process, and the two optimizers decide for each failure which side should change.
At test time, the agent uses only the evolved library and the trained policy.

We evaluate \method on four external medical benchmarks in ophthalmology and chest X-ray, namely FunBench~\cite{wei2025funbench}, OmniMedVQA~\cite{hu2024omnimedvqa}, ChestX-Det~\cite{lian2021structure} and NIH ChestX-ray14~\cite{wang2017chestx}.
With \mbox{Qwen3.5-4B} as the policy, \method reaches 75.9\% accuracy on ophthalmology, compared with 69.9\% for RL with a fixed library, and outperforms all compared VLMs and agentic frameworks in both domains and on two base models.
On these 298 DR questions, \method adopts the wrong grade in 36.2\% of cases and answers 40.6\% correctly, the best among all tool-using methods (\cref{fig:teaser}).

Our contributions are as follows.
\begin{itemize}
  \item We identify deference collapse in medical VLM agents, where the agent follows its tools whether or not they are correct, and show that it stems from both the tool library and the policy, so that improving either one alone leaves it unresolved.
  \item We propose \method, which co-evolves the tool library and the policy within one RL run. Two LLM optimizers plan a joint update for each failure, which edits the tools to supply dependable evidence and trains the policy on pilot rollouts to use it.
  \item Experiments on four external medical benchmarks, two domains and two base models show that \method outperforms RL with a fixed tool library, agentic frameworks and larger VLMs, and lowers the rate of adopting a wrong tool grade from 65.4\% to 36.2\%.
\end{itemize}

\section{Related Work}
\label{sec:related}

\subsection{Medical VLMs and Agents}
Medical VLMs and agents aim to support clinical diagnosis from medical images.
The existing methods are mainly two-fold.
1)~Medical VLMs adapt general models to clinical data.
LLaVA-Med~\cite{li2023llava} tunes a general VLM on biomedical instructions, Lingshu~\cite{xu2026lingshu} trains a generalist model on large-scale multimodal medical data, and MedVLM-R1, Med-R1 and MediX-R1~\cite{pan2025medvlm,lai2026med,mullappilly2026medix} further elicit clinical reasoning with RL.
These models answer from the image alone, and fine-grained findings such as small lesions or subtle grade differences remain difficult to read without dedicated expert models.
2)~Medical agents delegate perception and measurement to expert models.
OphAgent~\cite{wong2026ophagent}, MedAgent-Pro~\cite{wang2026medagent} and MedRAX~\cite{fallahpour2025medrax} coordinate classifiers, segmenters and guideline retrieval within hand-designed workflows, while MMedAgent-RL~\cite{xia2026mmedagent} and MedVistaGym~\cite{lu2026medvistagym} learn tool use with RL.
In both lines, the tool library is treated as a given part of the environment.
However, the toolsets of these agents are fixed in advance and remain unchanged during training, and the policy has to adapt to tool outputs that are not designed for it, including outputs that are wrong.
\method instead learns the tool library together with the policy that reads it, so that the evidence available to the agent improves together with the ability of the policy to use this evidence.

\subsection{Self-Evolving VLM Agents}
Self-evolving agents aim to improve themselves from their own experience.
For VLM agents, existing methods mainly update one of two components.
1)~Harness-side methods keep the VLM frozen and extend the evidence around it.
VisProg~\cite{gupta2023visual} and ViperGPT~\cite{suris2023vipergpt} let an LLM compose vision modules into executable programs, and Visual Sketchpad~\cite{hu2024visual} equips multimodal models with drawing and vision tools.
Tool creation, workflow search, code optimization and feature generation have also been explored for text-only LLM agents~\cite{cai2024large,qiu2025alita,hu2025automated,zhang2025aflow,lee2026meta,gong2025evolutionary,gong2025unsupervised,gong2025agentic}\backrefonly{gong2025evolutionary}.
Since the model is frozen, the harness can only work around the behavior the model already has.
2)~Weight-side methods keep the tools fixed and train the VLM to use them.
LLaVA-Plus~\cite{liu2024llava} learns tool use from instruction data, while DeepEyes~\cite{zheng2026deepeyes}, GRIT~\cite{fan2026grit} and OpenThinkIMG~\cite{su2025openthinkimg} train visual reasoning with verifiable rewards~\cite{shao2024deepseekmath,guo2025deepseek}, following tool-use RL for text-only agents~\cite{jin2025search,feng2026retool,qian2026toolrl}.
Off-policy guidance can further help when on-policy rollouts fail~\cite{yan2026learning}.
Since the tools are fixed, the policy can only learn to use the evidence the tools already provide.
However, the visual evidence a VLM agent receives and the way it reads that evidence are rarely improved together.
\method instead evolves the tool library of a VLM agent with its policy and plans the changes to both parts jointly for each failure.

\section{Problem Formulation}
\label{sec:formulation}

\paragraph{Agentic System.}
An input $x=(I,q)$ consists of a medical image $I$ and a question $q$ with candidate answers.
A medical agentic system consists of two parts, a policy $\pi_\theta$, which is a VLM with weights $\theta$, and a tool library $H$.
Each tool in $H$ is defined by a computation $f$, such as an expert model or a program, a renderer $\rho$ that turns its result into text, a description $d$ and a scope $\mathcal S$ of question types on which it is offered.
At turn $\ell$, the policy observes a history $h_\ell$ of the input, the offered tool descriptions and the previous interactions, and emits an action $a_\ell$, which is either one or more tool calls or a final answer.
Each call returns an observation $o_\ell$ from the library, so the policy and the library jointly determine the probability of a trajectory $\tau$
\begin{equation}
 p_{\theta,H}(\tau\mid x)
 =\prod_\ell
 \pi_\theta(a_\ell\mid h_\ell)\,
 P_H(o_\ell\mid x,h_\ell,a_\ell).
 \label{eq:interaction}
\end{equation}

\paragraph{Co-Evolution Problem.}
For a labeled input $(x,y)$, a trajectory receives a reward $R(\tau,y)$, and the system $(\theta,H)$ is evaluated by its expected reward
\begin{equation}
 J(\theta,H)=
 \mathbb E_{(x,y)}\,
 \mathbb E_{\tau\sim p_{\theta,H}(\cdot\mid x)}
 [R(\tau,y)].
 \label{eq:joint_objective}
\end{equation}
The two parts lie in different spaces.
The weights $\theta$ lie in a continuous space $\Theta$ and are updated by gradients, while the library $H$ lies in a discrete space $\mathcal H$ of programs and changes only through edits to the computation, renderer, description or scope of its tools.
Co-evolution seeks
\begin{equation}
 \max_{\theta\in\Theta,\,H\in\mathcal H}\ J(\theta,H)
 \label{eq:coevolution_problem}
\end{equation}
by updating both parts during training, and at inference the system consists of the final policy and library alone.
Since both $\theta$ and $H$ enter \cref{eq:interaction}, the value of a change in one part depends on the current state of the other.

\paragraph{Policy Optimization.}
With the library fixed, the policy is commonly trained with GRPO~\cite{shao2024deepseekmath}.
For each training question $x$, the policy samples a group of $K$ trajectories $\{\tau_i\}_{i=1}^{K}$, and the advantage of each trajectory is its reward normalized within the group,
\begin{equation}
 A_i=\frac{r_i-\overline r}{\sigma+\epsilon},
 \label{eq:grpo_advantage}
\end{equation}
where $r_i=R(\tau_i,y)$, and $\overline r$ and $\sigma$ are the mean and standard deviation of the rewards in the group.
The policy gradient then raises the probability of trajectories with a positive advantage and lowers that of the others.
A trajectory is thus reinforced only relative to others of its question, and a behavior that the policy never samples gets no learning signal.

\section{Method}
\label{sec:method}

\begin{figure*}[t]
  \centering
  \includegraphics[width=\linewidth]{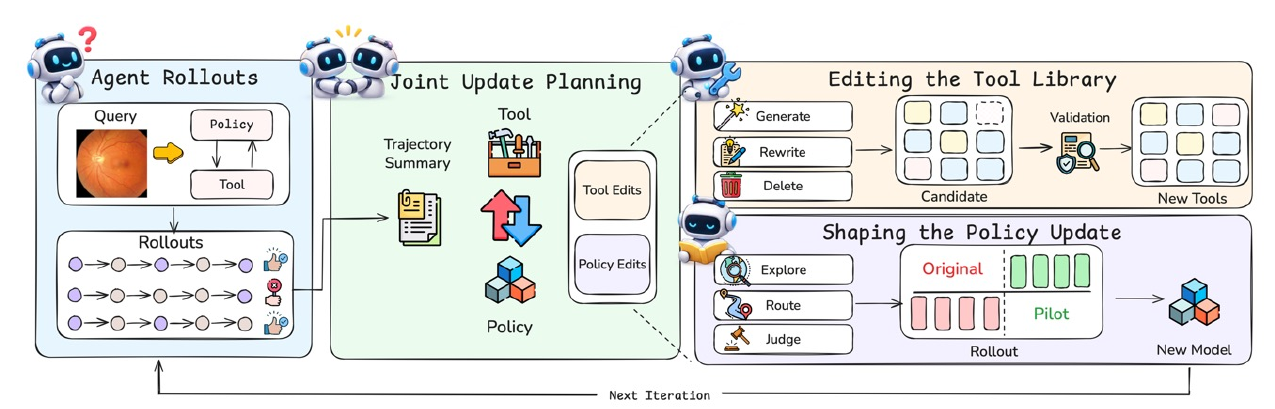}
  \caption{\textbf{Framework overview.} \method consists of three key components. 1)~In joint update planning, a tool optimizer and a policy optimizer turn the failures of the current system into one update for both parts. 2)~On the tool side, executable edits generate, rewrite or delete tools and enter the library only if they improve held-out accuracy. 3)~On the policy side, pilot rollouts join the rollout group of each question and are reinforced only if their reward exceeds the mean of the group.}
  \label{fig:framework}
\end{figure*}

\method optimizes the policy and the tool library within the same RL run.
As shown in \cref{fig:framework}, \method has three core components.
1)~Joint update planning lets a tool optimizer and a policy optimizer, two LLMs, analyze the failures of the current system and plan one update for both parts (\cref{sec:coordination}).
2)~The tool optimizer realizes the library's share of the update as executable tool edits (\cref{sec:tool_selection}).
3)~The policy optimizer realizes the policy's share through three operators that shape the policy update (\cref{sec:policy_adaptation}).
In both parts, a proposal of an optimizer is a hypothesis that the current system tests.
A tool edit enters the library only if it outperforms the current library on held-out data, and a pilot rollout is reinforced only if its reward exceeds its group mean.

In iteration $t$, the current system $(\theta_t,H_t)$ answers a batch of training questions, which yields trajectories $\mathcal D_t$.
The two optimizers plan an update $\mathcal P_t=(U_t,G_t)$ that consists of tool edits $U_t$ and operator instructions $G_t$.
The operator instructions produce pilot rollouts $\widetilde{\mathcal D}_t$, and $E$ removes the guidance from them before they join $\mathcal D_t$ in the policy update.
Finally, the tool edits are tested against the current library, and those that improve accuracy are admitted:
\begin{equation}
 \begin{aligned}
 \mathcal P_t&=\operatorname{Plan}(\mathcal D_t,H_t),\\
 \theta_{t+1}&=\operatorname{Update}\big(\theta_t;\,\mathcal D_t\cup E(\widetilde{\mathcal D}_t)\big),\\
 H_{t+1}&=\operatorname{Admit}(H_t,U_t;\,\theta_{t+1}).
 \end{aligned}
 \label{eq:coevolution}
\end{equation}
At inference, the system consists of $\theta_T$ and $H_T$ alone, and neither optimizer is involved.

\subsection{Joint Update Planning}
\label{sec:coordination}

A wrong answer can often be addressed in either part, by changing the evidence that the library provides or the way the policy acquires and reads it.
Since a change in one part alters the value of changes in the other (\cref{sec:formulation}), \method plans the updates of both parts together.
Both optimizers start from the same summary of $\mathcal D_t$, which reports for each question the distribution of answers, their correctness and the tools that these answers relied on, and both optimizers can inspect individual trajectories on demand.

Planning proceeds in two rounds.
In the first round, each optimizer proposes changes in its own space, tool edits for the tool optimizer and operator instructions for the policy optimizer.
Each may also request changes from the other, for example asking the tool optimizer to rewrite an output that overstates its verdict, or asking the policy optimizer to teach the use of a tool that is offered but never called.
In the second round, the tool optimizer answers the requests it received and commits its edits.
The policy optimizer then commits its operator instructions with these edits in view, using only tools of the current library $H_t$, since admitted edits take effect from the next iteration.
Edits conflicting with these instructions, such as deleting a tool an instruction uses, are postponed, and the other edits and instructions form the joint update $\mathcal P_t=(U_t,G_t)$ of iteration $t$.

\subsection{Editing the Tool Library}
\label{sec:tool_selection}

The tool optimizer shapes the evidence available to the policy without retraining any expert model.
Its three operators edit the tool components of \cref{sec:formulation}, each targeting a different kind of evidence.
1)~\emph{Generate} targets evidence that no tool provides and writes a new code tool that adds a measurement no expert model provides, such as a count of small lesions.
2)~\emph{Rewrite} targets evidence that exists but is hard to use.
It changes the code $f$ of a generated tool, or the renderer $\rho$ and description $d$ of any tool, while the expert models stay unchanged, for example so that a severity screen states which grades it cannot rule out.
3)~\emph{Delete} targets misleading evidence and removes a tool from the library, or narrows its scope $\mathcal S$ to exclude the question types where its output misleads the policy.

Every edit is code that is executed and checked, and no generated output may state an answer option or a diagnostic conclusion.
A checked edit is then tested against the current library on a held-out set $\mathcal V$ that the tool optimizer never sees, answered with the policy $\pi_{\theta_{t+1}}$ of this iteration.
For a candidate library $H'$ and the current library $H$, each affected question is answered $M$ times under each library with paired sampling seeds.
With $\chi(\tau,y)\in\{0,1\}$ indicating a correct answer, the net gain on question type $c$ is
\begin{equation}
 \Delta_c=
 \sum_{(x,y)\in\mathcal V_c}\frac{1}{M}
 \sum_{s=1}^{M}
 \left[\chi(\tau'_{x,s},y)-\chi(\tau_{x,s},y)\right],
 \label{eq:tool_gate}
\end{equation}
where $\mathcal V_c\subseteq\mathcal V$ contains the affected questions of type $c$, and $\tau'$ and $\tau$ are sampled under $H'$ and $H$.
A candidate that targets type $c^\star$ is admitted if $\Delta_{c^\star}>0$ and $\Delta_c>-\delta$ for every other type $c$, with a tolerance $\delta$.
Candidates are evaluated one at a time against the library with earlier admissions, so each admitted edit has its own measured contribution.

\subsection{Shaping the Policy Update}
\label{sec:policy_adaptation}

The policy optimizer reaches the policy only through training.
Each of its operators adds a behavior that the policy does not sample on its own to the group of $K$ rollouts that GRPO compares for each question, so that this comparison contains the contrast that the instruction targets.
An operator is issued as an instruction $(x,g,b)$ with a training question $x$, a short guidance text $g$ that never reveals the answer, and a point $b$ in a rollout $\tau$ of $x$, after which the policy continues under the guidance:
\begin{equation}
 \widetilde\tau=\tau_{\le b}\,\Vert\,\widetilde\tau_{>b},
 \qquad
 \widetilde\tau_{>b}\sim p_{\theta,H}(\cdot\mid\tau_{\le b},g).
 \label{eq:trajectory_branch}
\end{equation}
We call $\widetilde\tau$ a \emph{pilot rollout}, since the guidance pilots the policy toward a behavior it would not sample on its own.
Each instruction covers several samples and can be extended to questions of the same type within a fixed budget.

The three operators differ in the contrast that they add to the group.
1)~\emph{Explore} targets tools that are offered but never called.
As long as no rollout calls such a tool, the group says nothing about whether calling it helps.
Explore starts rollouts from the question ($b=0$) with guidance that names the tool, so that the group contrasts trajectories with and without it.
2)~\emph{Route} targets the procedure by which evidence is gathered, namely the order of calls, repeated calls and the decision to stop.
Its rollouts also start from the question and follow an alternative procedure, so that the group contrasts different uses of the same tools.
3)~\emph{Judge} targets how evidence is read.
It keeps a wrong rollout up to its last tool observation and lets the policy continue without further calls, under guidance on how to read what it has gathered, such as that a severity screen cannot rule out mild disease.
The new continuation and the failed one share every observation, so the group contrasts two readings of identical evidence.

For a question $x$ that receives $k_x$ pilot rollouts, the group of \cref{eq:grpo_advantage} is extended with them, and the advantages are normalized within the extended group:
\begin{equation}
 \begin{aligned}
 \mathcal B_x&=\{\tau_i\}_{i=1}^{K}\cup\{\widetilde\tau_j\}_{j=1}^{k_x},\\
 A_i&=\frac{r_i-\overline r_{\mathcal B_x}}{\sigma_{\mathcal B_x}+\epsilon},
 \end{aligned}
 \label{eq:pooled_advantage}
\end{equation}
where $i$ indexes all trajectories of $\mathcal B_x$, $r_i=R(\tau_i,y)$, and $\overline r_{\mathcal B_x}$ and $\sigma_{\mathcal B_x}$ are the mean and standard deviation of the rewards in $\mathcal B_x$.
A pilot rollout is thus tested like a tool edit, against what the current system already does.
It receives a positive advantage only when its reward exceeds the mean of the extended group, and a negative one when it falls below.
Before the update, $E$ removes the guidance, so that every pilot rollout is trained as the policy's own response to the plain question.
Copied prefixes and tool observations receive no loss, and generated sentences that echo the guidance are masked.
Let $p_{i,n}$ be the probability of the $n$-th generated token of trajectory $i$ in the guidance-free context.
Since pilot rollouts were sampled with the guidance in context, instead of an importance ratio, we optimize $\lambda A_i\,p_{i,n}/(p_{i,n}+\gamma)$ on their generated tokens, whose gradient scales the gradient of each log-probability by the weight
\begin{equation}
 w_{i,n}=
 \begin{cases}
 1, & \text{ordinary rollout},\\
 \lambda\gamma\, p_{i,n}/(p_{i,n}+\gamma)^2, & \text{pilot rollout},
 \end{cases}
 \label{eq:pilot_weight}
\end{equation}
with hyperparameters $\lambda$ and $\gamma$. This weight vanishes for tokens that the policy would hardly produce on its own and stays bounded.
The policy gradient is
\begin{equation}
 \nabla_\theta\mathcal L
 =-\frac{1}{Z}\sum_{i,n}
 m_{i,n}A_i w_{i,n}
 \nabla_\theta\log p_{i,n},
 \label{eq:policy_gradient}
\end{equation}
where $m_{i,n}$ is the loss mask and $Z=\sum_{i,n}m_{i,n}$.

\section{Experiments}
\label{sec:experiments}

We conduct extensive experiments on four external medical benchmarks to evaluate \method.
The experiments are organized to answer the following research questions.
\textbf{RQ1}: Does \method outperform existing medical VLMs and agents?
\textbf{RQ2}: Does \method mitigate deference collapse?
\textbf{RQ3}: How do the tool library and the policy contribute, and why must they evolve together?
\textbf{RQ4}: How do the two optimizers coordinate on a concrete failure?

\begin{table*}[t]
  \centering
  \small
  \setlength{\tabcolsep}{3.1pt}
  \renewcommand{\arraystretch}{1.1}
  \begin{tabular}{lcccccccccccc}
    \toprule
    & \multicolumn{6}{c}{Ophthalmology} & \multicolumn{6}{c}{Chest X-ray} \\
    \cmidrule(lr){2-7}\cmidrule(lr){8-13}
    & \multicolumn{2}{c}{FunBench} & \multicolumn{2}{c}{OmniMedVQA} & \multicolumn{2}{c}{Overall} & \multicolumn{2}{c}{ChestX-Det} & \multicolumn{2}{c}{NIH} & \multicolumn{2}{c}{Overall} \\
    \cmidrule(lr){2-3}\cmidrule(lr){4-5}\cmidrule(lr){6-7}\cmidrule(lr){8-9}\cmidrule(lr){10-11}\cmidrule(lr){12-13}
    Method & Acc & F1 & Acc & F1 & Acc & F1 & Acc & F1 & Acc & F1 & Acc & F1 \\
    \midrule
    \rowcolor{groupbg}\multicolumn{13}{c}{\textit{General VLMs}} \\
    Qwen3.5-4B & 58.4\std{1.9} & 55.7\std{1.9} & 60.3\std{0.5} & 60.2\std{0.5} & 59.7\std{0.9} & 57.6\std{1.2} & 56.4\std{0.6} & 55.6\std{0.9} & 64.2\std{1.2} & 63.5\std{1.2} & 59.5\std{0.2} & 58.5\std{0.9} \\
    Qwen3.5-9B & 60.7\std{0.6} & 57.5\std{0.2} & 66.6\std{0.5} & 66.5\std{0.5} & 64.9\std{0.3} & 60.8\std{0.8} & 56.4\std{1.0} & 56.6\std{0.9} & 65.1\std{0.4} & 61.2\std{0.7} & 59.8\std{0.5} & 58.3\std{0.8} \\
    Gemma-4-E4B~\cite{team2026gemma} & 38.8\std{0.8} & 34.3\std{0.7} & 59.3\std{0.9} & 59.3\std{0.9} & 53.2\std{0.8} & 48.1\std{0.3} & 46.5\std{0.3} & 47.2\std{0.4} & 52.2\std{0.2} & 50.2\std{0.2} & 48.7\std{0.1} & 48.3\std{0.2} \\
    InternVL2.5-8B~\cite{chen2024expanding} & 38.1\std{0.5} & 35.1\std{1.1} & 63.0\std{1.5} & 63.0\std{1.5} & 55.7\std{1.0} & 51.2\std{1.3} & 40.7\std{0.3} & 41.9\std{0.9} & 45.0\std{0.7} & 45.2\std{0.9} & 42.4\std{0.5} & 43.0\std{0.7} \\
    GRIT~\cite{fan2026grit} & 31.2\std{1.3} & 25.3\std{1.0} & 53.7\std{0.9} & 53.6\std{0.9} & 47.0\std{0.4} & 40.7\std{0.5} & 39.8\std{1.4} & 38.0\std{1.2} & 44.6\std{1.4} & 41.5\std{3.5} & 41.7\std{1.1} & 39.3\std{1.5} \\
    DeepEyes-7B~\cite{zheng2026deepeyes} & 34.4\std{1.5} & 32.4\std{1.3} & 54.8\std{0.3} & 54.7\std{0.3} & 48.8\std{0.6} & 44.8\std{1.4} & 40.1\std{0.7} & 38.8\std{1.5} & 47.3\std{0.4} & 43.4\std{2.5} & 42.9\std{0.3} & 40.5\std{1.7} \\
    \rowcolor{groupbg}\multicolumn{13}{c}{\textit{Medical VLMs}} \\
    LLaVA-Med~\cite{li2023llava} & 24.0\std{0.2} & 20.8\std{0.2} & 25.6\std{0.7} & 26.7\std{0.6} & 25.2\std{0.5} & 22.4\std{0.2} & 38.5\std{0.4} & 38.6\std{0.9} & 42.3\std{0.4} & 41.9\std{2.0} & 40.0\std{0.2} & 39.9\std{1.0} \\
    Lingshu-7B~\cite{xu2026lingshu} & 44.9\std{1.0} & 43.9\std{1.1} & 76.2\std{0.4} & 76.1\std{0.4} & 67.0\std{0.6} & 61.1\std{0.7} & 53.9\std{1.1} & 52.0\std{0.6} & 60.5\std{0.6} & 58.3\std{0.6} & 56.5\std{0.6} & 54.2\std{0.4} \\
    \rowcolor{groupbg}\multicolumn{13}{c}{\textit{RL-trained medical VLMs}} \\
    MedVLM-R1~\cite{pan2025medvlm} & 35.6\std{0.7} & 28.0\std{0.6} & 63.5\std{0.7} & 63.6\std{0.7} & 55.3\std{0.7} & 46.0\std{0.2} & 38.9\std{0.3} & 43.4\std{0.6} & 42.1\std{0.9} & 44.3\std{0.9} & 40.2\std{0.5} & 43.8\std{0.6} \\
    Med-R1~\cite{lai2026med} & 29.4\std{0.2} & 23.8\std{0.5} & 64.2\std{0.5} & 64.2\std{0.5} & 54.0\std{0.4} & 44.6\std{0.3} & 39.1\std{0.7} & 43.1\std{0.5} & 43.8\std{0.8} & 46.6\std{1.7} & 41.0\std{0.1} & 44.4\std{0.4} \\
    MediX-R1-8B~\cite{mullappilly2026medix} & 45.1\std{0.9} & 42.1\std{1.0} & 65.3\std{0.6} & 65.3\std{0.7} & 59.4\std{0.3} & 55.5\std{0.7} & 44.2\std{0.3} & 44.2\std{1.1} & 48.0\std{0.3} & 47.4\std{1.4} & 45.7\std{0.1} & 45.3\std{0.7} \\
    \rowcolor{groupbg}\multicolumn{13}{c}{\textit{Agentic frameworks}} \\
    OphAgent~\cite{wong2026ophagent} & 61.9\std{2.0} & 55.3\std{2.9} & 62.9\std{1.8} & 64.5\std{1.8} & 62.6\std{1.4} & 57.1\std{1.7} & -- & -- & -- & -- & -- & -- \\
    MedRAX~\cite{fallahpour2025medrax} & -- & -- & -- & -- & -- & -- & 55.1\std{0.7} & 55.8\std{1.0} & 62.7\std{1.3} & 58.9\std{0.5} & 58.1\std{0.3} & 57.0\std{0.6} \\
    MedAgent-Pro~\cite{wang2026medagent} & 58.3\std{2.3} & 54.9\std{1.6} & 73.6\std{0.9} & 73.6\std{0.9} & 69.1\std{0.2} & 64.2\std{0.2} & 50.5\std{0.6} & 53.7\std{0.4} & 59.6\std{1.4} & 60.2\std{1.7} & 54.1\std{0.8} & 56.1\std{0.6} \\
    \rowcolor{oursheadbg}\multicolumn{13}{c}{\textit{Ours}} \\
    \rowcolor{oursbg}\method{}-Gemma-4-E4B & 61.1\std{0.8} & 55.1\std{1.2} & 74.6\std{0.2} & 75.0\std{0.1} & 70.6\std{0.3} & 64.5\std{0.7} & 60.4\std{1.0} & 64.1\std{0.6} & 67.8\std{0.3} & 66.8\std{0.5} & 63.3\std{0.6} & 65.1\std{0.6} \\
    \rowcolor{oursbg}\method{}-Qwen3.5-4B & \textbf{67.5}\std{1.4} & \textbf{62.2}\std{1.9} & \textbf{79.4}\std{0.2} & \textbf{79.5}\std{0.2} & \textbf{75.9}\std{0.4} & \textbf{69.6}\std{1.0} & \textbf{61.4}\std{0.3} & \textbf{64.4}\std{0.5} & \textbf{68.8}\std{0.4} & \textbf{68.7}\std{0.7} & \textbf{64.3}\std{0.3} & \textbf{66.0}\std{0.6} \\
    \bottomrule
  \end{tabular}
  \caption{\textbf{Overall comparison.} Accuracy and macro-F1 over option letters in \% on the ophthalmology and chest X-ray benchmarks, reported as mean{\scriptsize$\pm$}standard deviation over three runs with different random seeds. -- denotes not evaluated, and the best results are in bold.}
  \label{tab:main}
\end{table*}

\subsection{Experimental Setup}
\label{sec:setup}

\paragraph{Datasets and Metrics.}
We evaluate \method on four external medical benchmarks in two imaging domains.
1)~FunBench~\cite{wei2025funbench} and 2)~OmniMedVQA~\cite{hu2024omnimedvqa} provide 700 and 1,680 ophthalmic questions on color fundus photography, optical coherence tomography and ultra-widefield imaging.
3)~ChestX-Det~\cite{lian2021structure} and 4)~NIH ChestX-ray14~\cite{wang2017chestx} provide 2,325 and 1,494 chest X-ray questions.
Training questions come from other public datasets, so that no test benchmark is seen during training.
We report accuracy and macro-F1, where each option letter of a question is treated as a separate class, so that a model with a systematic preference for particular answer positions is penalized.

\paragraph{Implementation.}
We apply \method to \mbox{Qwen3.5-4B} and \mbox{Gemma-4-E4B} with Claude Sonnet~5.5 as both optimizers.
Training runs for 50 iterations, starting from 22 expert tools in ophthalmology and 6 expert tools in chest X-ray.
\Cref{tab:main,tab:ablation} report three runs that sample with a temperature of 0.7, and all other analyses use greedy decoding on \mbox{Qwen3.5-4B} in ophthalmology unless otherwise stated.

\paragraph{Baselines.}
We compare \method with 14 baselines in four categories, namely general VLMs, medical VLMs, RL-trained medical VLMs and agentic frameworks, where the agentic frameworks use the same base VLM and expert tools as \method.
As references, we also report the untrained agent with the initial library $H_0$ and GRPO~\cite{shao2024deepseekmath}, which trains the policy on the same data with $H_0$ fixed.

\paragraph{Variants.}
We design six variants of \method in two groups.
The first group removes one optimizer.
1)~\emph{w/o tool opt.} removes the tool optimizer, so the library stays at $H_0$ while the policy is trained with pilot rollouts.
2)~\emph{w/o policy opt.} removes the policy optimizer, so the policy is trained with plain GRPO while the library evolves.
3)~\emph{Frozen policy} further freezes the policy while the library evolves.
The second group keeps both optimizers without joint update planning.
4)~\emph{w/o comm.} runs both optimizers in every iteration without exchanging plans or requests.
5)~\emph{Alternating} updates only one part per iteration, switching between the policy and the library.
6)~\emph{Sequential} first evolves the library with a frozen policy and then trains the policy on this library.

\subsection{Overall Comparison (RQ1)}
\label{sec:main_results}

\Cref{tab:main} reports the accuracy and macro-F1 of all methods on both domains.
\method achieves the best results on every benchmark and metric, demonstrating its effectiveness for medical agents.
For example, \mbox{\method{}-Qwen3.5-4B} achieves 75.9\% accuracy and 69.6\% F1 on ophthalmology, substantially higher than the strongest baseline MedAgent-Pro with 69.1\% and 64.2\%.
On chest X-ray, it achieves 64.3\% accuracy and 66.0\% F1, compared with 59.8\% and 58.3\% for the strongest baseline \mbox{Qwen3.5-9B}.
It also surpasses the strongest baseline of each benchmark, by 5.6, 3.2, 5.0 and 3.7 points in accuracy on FunBench, OmniMedVQA, ChestX-Det and NIH.
The improvement also generalizes across base models.
\method raises \mbox{Gemma-4-E4B} from 53.2\% to 70.6\% on ophthalmology and from 48.7\% to 63.3\% on chest X-ray.
Larger general VLMs and medical VLMs also remain well below \method in both domains.
\mbox{Qwen3.5-9B} and \mbox{Lingshu-7B} reach only 64.9\% and 67.0\% on ophthalmology, and all RL-trained medical VLMs remain below 60\% in both domains, suggesting that reasoning learned in the weights alone is insufficient for fine-grained medical diagnosis.
Agentic frameworks reach at most 69.1\% on ophthalmology, and on chest X-ray both MedRAX and MedAgent-Pro fall below the 59.5\% of the base model without tools.
This suggests that the bottleneck lies not in the tools themselves but in the mismatch between the policy and the tool library, which \method resolves by letting both parts adapt to each other.

\subsection{Deference Collapse (RQ2)}
\label{sec:deference}

\begin{figure}[t]
  \centering
  \begin{subfigure}[b]{0.49\linewidth}
    \centering
    \includegraphics[width=\linewidth]{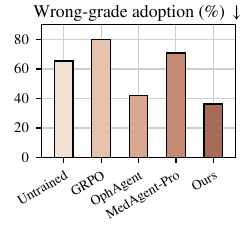}
    \caption{}
    \label{fig:def_adopt}
  \end{subfigure}\hfill
  \begin{subfigure}[b]{0.49\linewidth}
    \centering
    \includegraphics[width=\linewidth]{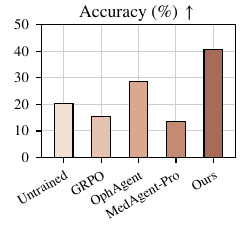}
    \caption{}
    \label{fig:def_acc}
  \end{subfigure}
  \caption{\textbf{Deference collapse.} (a)~Rate of adopting the wrong grade and (b)~accuracy on the 298 external DR grading questions where the grading tool is wrong.}
  \label{fig:deference}
\end{figure}

\begin{figure}[t]
  \centering
  \includegraphics[width=\linewidth]{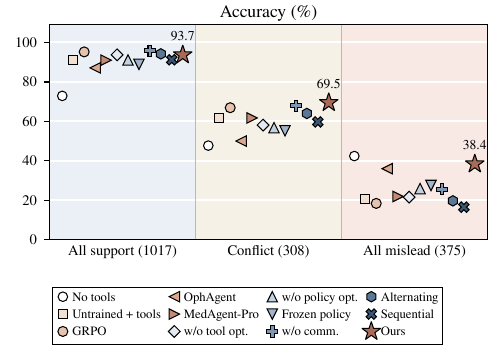}
  \caption{\textbf{Accuracy by tool evidence.} External questions are grouped by what the initial expert tools say: all informative tools support the correct answer, the tools conflict, or all of them support wrong options. On the other 680 questions without informative tool output, \method reaches 77.6\% and GRPO 62.2\%.}
  \label{fig:evidence}
\end{figure}

\paragraph{Wrong Tool Outputs.}
We first evaluate all agents on the 298 external DR grading questions where the grading tool returns a wrong grade, and report the rate of adopting this grade and the accuracy.
As shown in \cref{fig:deference}, RL with a fixed library aggravates deference.
GRPO adopts the wrong grade in 80.2\% of cases, compared with 65.4\% for the untrained agent, and its accuracy drops to 15.4\%.
Agentic frameworks only partially mitigate this problem.
OphAgent adopts the wrong grade less often, in 42.3\% of cases, but answers only 28.5\% correctly, which indicates that doubting a tool is insufficient unless the agent can also find the correct grade.
In contrast, \method achieves both the lowest adoption rate of 36.2\% and the highest accuracy of 40.6\%.

\paragraph{Reliance on Tools.}
To examine whether this behavior extends beyond DR grading, we group all external questions by what the initial expert tools say about them.
For each question, an LLM judges which options the output of each tool supports, and the question is labeled as 1)~\emph{all support} if the informative outputs support only the correct answer, 2)~\emph{conflict} if they support both the correct answer and incorrect options, and 3)~\emph{all mislead} if they support only incorrect options.
As shown in \cref{fig:evidence}, when all informative tools point to wrong options, every baseline that uses tools falls below the 42.4\% of the model without tools, and GRPO drops to 18.4\%.
In contrast, \method reaches 38.4\%, more than twice the accuracy of GRPO, while keeping 93.7\% when the tools agree on the correct answer, on par with GRPO with 95.2\%.
When the tools conflict, \method also achieves the best accuracy of 69.5\%.
Notably, every variant of \method stays below 28\% on the all-mislead questions, including the alternating and sequential variants.
These results demonstrate that the policy learns when to follow its tools and when to doubt them, and that this ability emerges from the joint evolution of both parts.

\subsection{Co-Evolution of Tools and Policy (RQ3)}
\label{sec:coevolution}

\begin{table}[t]
  \centering
  \small
  \setlength{\tabcolsep}{6pt}
  \begin{tabular}{lcccc}
    \toprule
    Variant & Fun. & Omni & All & $\Delta$ \\
    \midrule
    \rowcolor{ablbg}\textbf{\method} & \textbf{67.5}\std{1.4} & \textbf{79.4}\std{0.2} & \textbf{75.9}\std{0.4} & -- \\
    \rowcolor{groupbg}\multicolumn{5}{c}{\textit{One optimizer removed}} \\
    w/o tool opt. & 65.3\std{1.3} & 73.6\std{0.6} & 71.1\std{0.8} & $-$4.8 \\
    w/o policy opt. & 63.4\std{0.4} & 71.0\std{0.8} & 68.8\std{0.7} & $-$7.1 \\
    Frozen policy & 65.1\std{1.6} & 68.2\std{1.0} & 67.3\std{0.3} & $-$8.6 \\
    \rowcolor{groupbg}\multicolumn{5}{c}{\textit{Both optimizers, no joint planning}} \\
    w/o comm. & 66.4\std{0.6} & 75.6\std{0.2} & 72.9\std{0.3} & $-$3.0 \\
    Alternating & 65.4\std{0.5} & 72.4\std{0.6} & 70.4\std{0.3} & $-$5.5 \\
    Sequential & 66.0\std{1.0} & 69.5\std{0.7} & 68.5\std{0.4} & $-$7.4 \\
    \rowcolor{groupbg}\multicolumn{5}{c}{\textit{Fixed library}} \\
    GRPO~\cite{shao2024deepseekmath} & 65.4\std{0.2} & 71.8\std{1.5} & 69.9\std{1.0} & $-$6.0 \\
    Untrained + tools & 63.8\std{0.1} & 67.8\std{0.8} & 66.6\std{0.6} & $-$9.3 \\
    \bottomrule
  \end{tabular}
  \caption{\textbf{Ablation study.} Accuracy in \% on \mbox{Qwen3.5-4B}, reported as mean{\scriptsize$\pm$}standard deviation over three runs with different random seeds. $\Delta$ is the change in overall accuracy from the full method.}
  \label{tab:ablation}
\end{table}

\begin{figure}[t]
  \centering
  \begin{subfigure}[b]{0.49\linewidth}
    \centering
    \includegraphics[width=\linewidth]{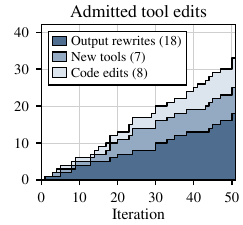}
    \caption{}
    \label{fig:tool_cum}
  \end{subfigure}\hfill
  \begin{subfigure}[b]{0.49\linewidth}
    \centering
    \includegraphics[width=\linewidth]{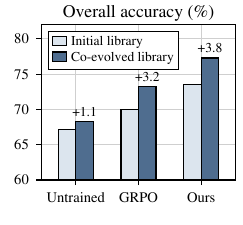}
    \caption{}
    \label{fig:tool_swap}
  \end{subfigure}
  \caption{\textbf{Library evolution and library swap.} (a)~Cumulative number of admitted tool edits by kind, where code edits include one deletion. (b)~Overall accuracy of each policy with the initial and the co-evolved library. The axis starts from 60\%.}
  \label{fig:toolside}
\end{figure}

We first ablate each component of \method, and then analyze how the library evolves and interacts with the policy.

\paragraph{Ablation Study.}
\Cref{tab:ablation} yields three observations.
1)~Both optimizers contribute substantially to \method.
Without the tool optimizer, accuracy drops from 75.9\% to 71.1\%, comparable to the 69.9\% of GRPO, indicating that policy training brings limited improvement when the tool library is fixed.
Without the policy optimizer, accuracy drops to 68.8\%, also comparable to GRPO, and with a frozen policy the evolved library improves the untrained agent by only 0.7 points, indicating that library edits provide limited benefit to a policy that is not guided to use them.
2)~The two optimizers become complementary through joint update planning.
Relative to GRPO, which trains the policy with neither optimizer, adding only the policy optimizer or only the tool optimizer changes accuracy by 1.2 and $-$1.1 points.
Adding both without communication improves it by 3.0 points, more than the sum of their individual effects, and joint planning doubles this gain to 6.0 points, which suggests that the two optimizers complement each other and that their updates are most effective when planned together.
3)~Communication contributes 3.0 points, as a joint update addresses the same failure from both parts, as illustrated in \cref{sec:case}.
Alternating and sequential updates reach only 70.4\% and 68.5\%, comparable to removing the tool and the policy optimizer respectively, which indicates that the two parts are most effective when their updates are planned and made jointly within the same training iteration.

\paragraph{Evolution of the Tool Library.}
As shown in \cref{fig:tool_cum}, the tool optimizer admits 33 edits over 50 training iterations, among which 18 rewrite only how an existing tool presents its output, 7 generate new code tools, 7 edit the code of generated tools and 1 deletes a tool.
This indicates that most edits keep the expert models unchanged and change only the evidence that reaches the policy.

\paragraph{Library Swap.}
To disentangle the library and the policy, we pair each trained policy with the initial and the co-evolved library under greedy decoding in \cref{fig:tool_swap}.
The co-evolved library improves every policy, and its gain grows with policy training, from 1.1 points for the untrained policy to 3.2 for GRPO and 3.8 for \method.
The \method policy is also the strongest with either library. It reaches 73.5\% with the initial library and 77.3\% with the co-evolved one.
These results demonstrate that the policy improves during co-evolution, and that the edited library is most useful to a policy that has learned to read its outputs.

\subsection{Case Study (RQ4)}
\label{sec:case}

\begin{figure}[t]
  \centering
  \includegraphics[width=\linewidth]{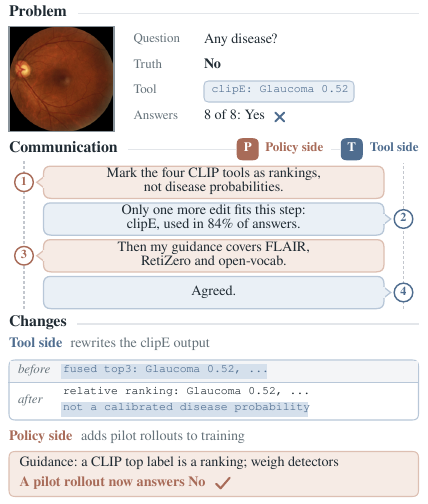}
  \caption{\textbf{Case study.} Zero-shot CLIP tools rank glaucoma first on a fundus image labeled normal, and all eight trajectories answer that disease is present. In response, the two optimizers agree on one joint update that rewrites the output of the most-called CLIP tool and covers the others through guidance in pilot rollouts.}
  \label{fig:case}
\end{figure}

\Cref{fig:case} shows how the two optimizers handle one training question at iteration 47.
The fundus image is labeled normal, but the zero-shot CLIP ensemble ranks glaucoma first with a score of 0.52, and all eight trajectories answer that disease is present, although the dedicated detectors, including a glaucoma work-up, are negative.
The policy optimizer notices that the policy reads this ranking as a disease probability and asks the tool optimizer to mark the outputs of all four CLIP-based tools as relative rankings.
Since only one more tool edit fits in this iteration, the tool optimizer rewrites the output of the CLIP ensemble, which is called in 84\% of the answers to this question type, and the policy optimizer covers the other three tools by guidance.
The rewritten output states that the ranking is not a calibrated disease probability, and is admitted with a net gain of 3.75 questions.
On the policy side, a Judge instruction asks the policy to weigh the dedicated detectors over the zero-shot ranking, and one of the three pilot rollouts answers correctly, a learning signal that ordinary trajectories cannot provide.
This case shows that joint planning lets the two optimizers divide one failure between the two parts.

\section{Conclusion}
\label{sec:conclusion}

In this paper, we identify deference collapse in medical VLM agents, where the agent follows its tools whether they are right or not, and show that optimizing either the policy or the tool library alone does not resolve it.
We propose \method, which co-evolves the policy and the tool library within the same RL run, where a tool optimizer and a policy optimizer plan one joint update per iteration that edits the tool library and guides the policy through pilot rollouts.
On four external medical benchmarks and two base models, \method outperforms RL with a fixed library, agentic frameworks and larger VLMs. It also adopts wrong tool outputs less often than all compared methods, and learns when to follow its tools and when to doubt them.
Further analyses show that the edited library is most useful to a policy that has learned to read it, and that the two optimizers are most effective when they plan their updates together.
We hope that \method encourages future medical agents to treat the tools and the policy as one evolving system.

{
    \small
    \bibliographystyle{ieeenat_fullname}
    \bibliography{main}
}


\end{document}